\documentclass[conference]{IEEEtran}
\IEEEoverridecommandlockouts
\usepackage{cite}
\usepackage{amsmath,amssymb,amsfonts}
\usepackage{algorithmic}
\usepackage{graphicx}
\usepackage{textcomp}
\usepackage{booktabs}
\usepackage{multirow}
\usepackage{xcolor}
\usepackage{hyperref}
\def\BibTeX{{\rm B\kern-.05em{\sc i\kern-.025em b}\kern-.08em
    T\kern-.1667em\lower.7ex\hbox{E}\kern-.125emX}}
\begin{document}

\title{DTS2: A Decoupled Two-Stage Semantic Alignment Framework for Nighttime Infrared and Visible Image Fusion}

\author{
    Ziyang Liu$^{1}$ \quad 
    Hui Li$^{1}$* \quad 
    Chunyang Cheng$^{2}$ \quad 
    Zhongwei Shen$^{3}$ \\ 
    Xiaoqing Luo$^{1}$ \quad 
    Gulimila Kezierbieke$^{4}$ \quad 
    Xiaoning Song$^{1}$ \quad 
    Xiaojun Wu$^{1}$ \\
    \noalign{\vspace{3pt}}
    \small $^{1}$ School of Artificial Intelligence and Computer Science, Jiangnan University, Wuxi, China \\
    \small $^{2}$ Wuxi School of Medicine, School of Food Science and Technology, Jiangnan University, Wuxi, China \\
    \small $^{3}$ School of Electronic and Information Engineering, Suzhou University of Science and Technology, Suzhou, China \\
    \small $^{4}$ College of Computer and Information Engineering, Xinjiang Agricultural University, Urumqi, China \\
    \tt\small 6243114023@stu.jiangnan.edu.cn, \{lihui.cv, chunyang\_cheng, xqluo, x.song, wu\_xiaojun\}@jiangnan.edu.cn, \\
    {\tt\small shenzw\_cv@163.com, glml@xjau.edu.cn}
    \thanks{*Corresponding author. This work was supported by the National Key R\&D Program of China (2023YFE0116300), the National Natural Science Foundation of China (62202205, U25A20527, 62306203), the Natural Science Foundation of Xinjiang Uygur Autonomous Region (2025D01A50) and the National Key R\&D Program of China
    under Grant (2023YFF1105102, 2023YFF1105105).}
}

\maketitle

\begin{abstract}

Constrained by the scarcity of paired low-light and normal-light images in the infrared and visible image fusion domain, existing nighttime image fusion methods often rely on unsupervised strategies, frequently leading to color distortion and detail loss. To address this issue, We propose a Decoupled Two-Stage Semantic Alignment Framework. First, we design a Decoupled Two-Stage Semantic Alignment mechanism (DTS2). In Stage 1, a visible encoder is trained on low-light enhancement datasets to restore details and suppress darkness. In Stage 2, an infrared encoder and a fusion decoder are trained to integrate thermal radiation and complementary features. During inference, these components are cascaded into an end-to-end model, enabling simultaneous enhancement and fusion without paired data. Furthermore, we introduce a Multi-Scale Texture Refinement Module (MSTRM) and a Darkness-Aware Feature Enhancement Module (DAFEM) to improve texture contrast and dark-region details. Extensive experiments demonstrate that our method achieves superior performance, outperforming state-of-the-art algorithms across multiple metrics. The code will be available at  \href{https://github.com/Vegetvigbird/DTS2}{https://github.com/Vegetvigbird/DTS2}.

\end{abstract}


\section{Introduction}
\label{sec:intro}
Infrared and visible image fusion is a core task in multimodal image fusion, aiming to integrate complementary information from the two modalities to generate high-quality fused images that retain rich texture details of visible images and clear thermal radiation targets of infrared images. In recent years, existing deep learning-based fusion methods have achieved significant development and demonstrated superior performance.

\begin{figure}
    \centering
    \includegraphics[width=0.95\linewidth]{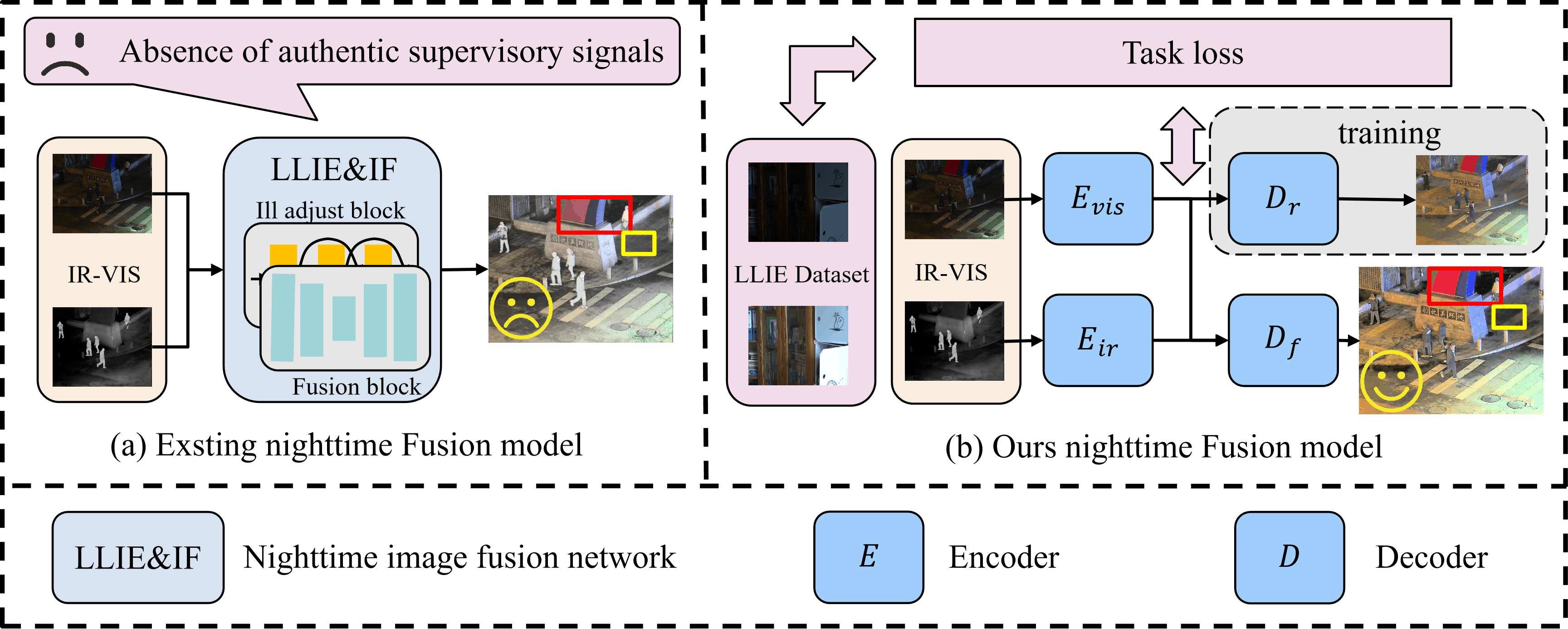}
    \caption{Comparison of workflows between existing methods and the proposed method.}
    \label{fig:introduction}
    \vspace{-0.6 cm}
\end{figure}

However, most of these methods are ill-suited for low-light scenarios due to the inherent imaging limitations of dual modalities under insufficient illumination—visible images suffer from severe information loss (e.g., blurred textures, uneven brightness) while infrared images lack detailed texture and color, making common fusion methods ineffective in handling such degradation.
To address the aforementioned challenges, researchers have proposed unified end-to-end nighttime fusion methods that integrate enhancement and fusion processes. As shown in Fig. \ref{fig:introduction} (a), these methods can be broadly categorized into two types: enhancement-driven fusion\cite{chen2024lenfusion} \cite{tang2023divfusion} and generative model-based fusion\cite{zhang2024dispel} \cite{chen2025sdsfusion}.

% To address the aforementioned challenges, researchers have proposed unified end-to-end nighttime fusion methods that integrate enhancement and fusion processes, which can be broadly categorized into two types: enhancement-driven fusion \cite{chen2024lenfusion} \cite{tang2023divfusion} and generative model-based fusion\cite{zhang2024dispel} \cite{chen2025sdsfusion}.

Enhancement driven methods incorporate enhancement modules to improve visible image quality and reduce information loss. However, the disconnected objectives between enhancement and fusion often prevent optimal performance. 
Generative model-based methods synthesize fused results directly, thereby enhancing robustness against image degradation. However, they still suffer from a scarcity of paired low-light/normal-light training datasets, which often leads to structural distortions or semantic inconsistencies in the output. 

To address nighttime image fusion challenges, we propose a Decoupled Two-Stage Semantic
Alignment Framework, as shown in Fig. \ref{fig:introduction} (b). We first introduce the Decoupled Two-Stage Alignment Semantic Mechanism (DTS2), which segregates enhancement and fusion training to resolve the issue of data scarcity in the image fusion domain and address feature distribution mismatches between enhancement and fusion features.
For detail optimization, the Multi-Scale Texture Refinement Module (MSTRM) captures salient textures via a coarse-to-fine workflow using parallel dilated convolutions and edge operators. Additionally, inspired by \cite{jeon2024low}, the Darkness-Aware Feature Enhancement Module (DAFEM) is designed to restore latent information, it employs Adaptive Gamma Correction (AGC) and Transmission Map Estimation (TME) to dynamically blend features through Progressive Feature Enhancement (PFE). This synergistic design effectively restores dark-zone details while safeguarding bright areas, suppressing low-light artifacts and significantly elevating cross-modal fusion quality.

In summary, the primary contributions of this work are as follows:

(1) A Decoupled Two-Stage Semantic Alignment mechanism is proposed, which effectively mitigates data scarcity and resolves the Target Gap between tasks. By segregating enhancement and fusion into independent training phases, it ensures robust feature distribution alignment.

(2) A Multi-Scale Texture Refinement Module is designed to utilize a coarse-to-fine workflow. By integrating parallel dilated convolutions with edge operators, this module significantly sharpens structural contours and enhances fine-grained textural contrast.

(3) A Darkness-Aware Feature Enhancement Module is introduced to perform adaptive brightness correction at the feature level. Through the synergy of AGC, TME, and PFE, it restores latent dark-zone details while  safeguarding the integrity of bright regions.

(4) Extensive qualitative and quantitative experiments were coducted, demonstrating excellent performance of our method compared to other state-of-the-art fusion methods.

\begin{figure*}[!ht]    
    \vspace{-1cm} 
    \centering
    \includegraphics[width=0.90\linewidth]{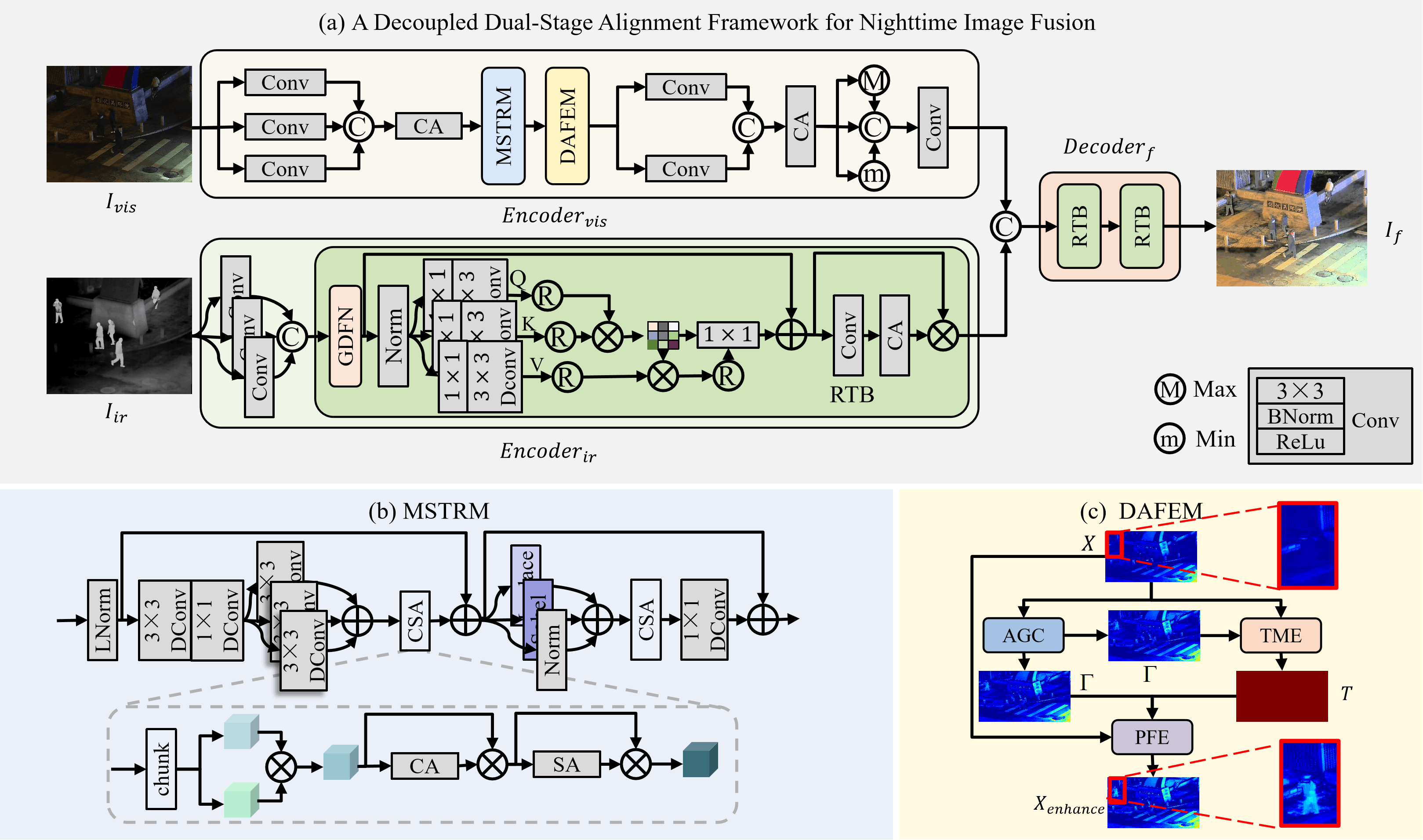} 
    \caption{Overall framework of the DDSAF. (a) is the overall framework of the model, (b) is the Multi-Scale Texture Refinement Module (MSTRM), and (c) is the Darkness-Aware Feature Enhancement Module (DAFEM).}
    \label{fig:CEDF_framework}
    \vspace{-0.3cm}
\end{figure*}

\section{METHODS}
\subsection{Overall Framework}
The overall architecture of our proposed framework is conceptually illustrated in Fig. \ref{fig:CEDF_framework} (a).  \( I_{vis} \) and \( I_{ir} \) indicate the infrared image and visible image, RTB stands for Restormer Block\cite{zamir2022restormer}. The \(I_{vis}\) is first converted to the HVI color space \cite{yan2025hvi}, with the I channel component employed as the input. \(Encoder_{vis}\) is used to extract the features and simultaneously perform adaptive brightness enhancement on the features of \(I_{vis}\). \(Encoder_{ir}\) is employed to extract the features of \(I_{ir}\), and finally multi-modal fusion is conducted through \(Decoder_{f}\) to obtain \(I_f\).

\subsection{Multi-Scale Texture Refinement Module}
To address the fundamental challenges of texture blurring and insufficient contrast in low-light visible image, we introduce a Multi-Scale Texture Refinement Module (MSTRM). As shown in Fig. \ref{fig:CEDF_framework} (b).

Designed to preserve fine-grained textures while simultaneously boosting contrast, MSTRM adopts an efficient three-stage, coarse-to-fine optimization workflow. First, parallel dilated convolutions are employed to capture multi-scale textural features, establishing a robust foundational representation.
Second, channel and spatial attention mechanisms are utilized to adaptively emphasize feature channels and spatial regions critical to the fusion process. Finally, edge detection operators are integrated to further sharpen high-frequency information and structural contours, significantly enhancing detail information and contrast.

\subsection{Darkness-Aware Feature Enhancement Module}

To address the issue of detail information loss in dark regions of low-light images, inspired by \cite{jeon2024low}, we proposes a darkness-aware feature enhancement module (DAFEM) that operates on feature maps. As shown in Fig. \ref{fig:CEDF_framework} (c).
By dynamically adjusting the magnitude of feature vectors, the module effectively compensates for the information attenuation induced by low light, thereby amplifying the latent texture and structural information embedded within the low-light features. This enables subsequent fusion processes to more effectively utilize the details from dark regions. DAFEM is comprised of three core components, which are detailed below:

\textbf{Adaptive Gamma Correction (AGC)}

The gamma value is computed pixel-wise to adjust feature amplitudes non-linearly, based on the local feature intensity:

\begin{equation}
\gamma \left ( X \right ) =1+ \mu \cdot \sigma \left ( \alpha \cdot \left ( 1-M\left ( X \right )  \right )  \right ) 
\end{equation}
where $M(X)$ is the maximum activation across channels of the input feature $X$, $\sigma$ denotes the sigmoid function, and $\mu$ and $\alpha$ are learnable parameters. This formulation ensures aggressive correction in dark regions and minimal adjustment in bright areas.

The gamma-corrected feature map is derived as:

\begin{equation}
    % \Gamma  =X \oslash \frac{1}{\gamma \left ( X \right ) } 
    \Gamma = X^{\frac{1}{\gamma}}
\end{equation}
This step boosts feature values in a spatially varying manner, compensating for illumination loss.

\textbf{Transmission Map Estimation (TME)}

The transmission map $T$ quantifies darkness intensity by comparing original and corrected features:

\begin{equation}
    T=\frac{1-M\left ( X \right ) +\epsilon  }{1-M\left ( \Gamma  \right ) +\epsilon  } 
\end{equation}
where $\epsilon$ is a small constant for stability. The ratio captures relative enhancement, with low $T$ indicating highly darkened regions that require more correction.

\textbf{Progressive Feature Enhancement (PFE)}

The final enhanced features are obtained through a weighted fusion of original and gamma-corrected maps using $T$ as a guide:

\begin{equation}
     X_{enhanced}=T\otimes  X+\left ( 1-T \right ) \otimes  \Gamma  
\end{equation}
where $\otimes$ denotes element-wise multiplication. This blending preserves natural features in bright areas and emphasizes corrected features in dark areas, avoiding artifacts while improving contrast.

\subsection{Training Strategy: Decoupled Two-Stage Semantic Alignment Mechanism}

The DTS2 designed to effectively tackle the challenges of data scarcity and target gap in nighttime image fusion. Specific details as follows.

\textbf{Stage 1: Low-Light Enhancement Capability Training}

The training objective of Stage 1 is to train \(E_{vis}\) (visible encoder) to recover details from low-light images and align its feature distribution with that of normal-light images.  
For each training sample \((I_{vis}^{LLIE}, I_{gt}^{LLIE})\) sourced from the LLIE dataset,
we first perform feature extraction:
\begin{equation}
    F_{vis}^{en}=E_{vis}\left (I_{vis}^{LLIE}\right ), F_{gt}=E_{gt}\left (I_{gt}^{LLIE}\right )
\end{equation}
where \(F_{vis}^{en}\) (output of the visible encoder \(E_{vis}\)) denotes the enhanced features and \(F_{gt}\) (output of the ground truth encoder \(E_{gt}\)) denotes the reference features; \(E_{vis}\) and \(E_{gt}\) have the same structure.

Next, we conduct image reconstruction:
\begin{equation}
    I_{vis}^{en} = D_{r}^{vis}(F_{vis}^{en}), \hat{I}_{gt} = D_{r}^{gt}(F_{gt})
\end{equation}
where \(I_{vis}^{en}\) (output of the visible decoder \(D_{r}^{vis}\)) denotes the enhanced image, and \(\hat{I}_{gt}\) (output of the ground truth decoder \(D_{r}^{gt}\)) denotes the reconstructed ground truth. \(D_{r}^{vis}\) and \(D_{\text{r}}^{\text{gt}}\) have the same structure.

In Stage 1, we adopt the following loss function:
\begin{equation}
    \mathcal{L} _{stage1} = \mathcal{L} _{task} + \mathcal{L} _{rec} + \mathcal{L} _{cosine}
\end{equation}

\(\mathcal{L} _{task}\) ensures that the enhanced image retains critical information from the source while improving visual quality:
\begin{equation}
    \mathcal{L} _{task} = \lambda _{1} \mathcal{L} _{int}^{1} + \lambda _{2} \mathcal{L} _{ssim}^{1}+\lambda _{3} \mathcal{L} _{prep}+\lambda _{4} \mathcal{L} _{grad}^{1}
\end{equation}
\(\mathcal{L} _{int}^{1} = \frac{1}{HW}\left \| I_{vis}^{en} - I_{gt} \right \|_{1} \) ensures pixel-level intensity and contrast fidelity by minimizing the $L1$ distance between the enhanced image \(I_{vis}^{en}\) and the ground truth image \(I_{gt}\). \(\mathcal{L} _{prep}= \sum_{d}^{D}  \left \| \phi _{d}\left ( I_{vis}^{en} \right ) - \phi _{d}\left ( I_{gt}  \right )   \right \| _{2}^{2} \) aligns high-level semantic features of the enhanced image and ground truth using a pre-trained VGG-16 network, improving perceptual naturalness. \(\mathcal{L} _{grad}^{1} = \frac{1}{HW}\left \| \bigtriangledown I_{vis}^{en}-\bigtriangledown I_{gt} \right \|_{1} \) constrains gradient consistency between the enhanced image and ground truth via the Sobel operator, protecting edge details and high-frequency information. $\lambda _{1}$, $\lambda _{2}$, $\lambda _{3}$ and $\lambda _{4}$ are all balance parameters that adjust the relative importance of the corresponding loss components.

\(\mathcal{L}_{rec}\) is the reconstruction loss between the original normal-light ground truth \(I_{gt}\) and its reconstructed output \(\hat{I}_{gt}\) (where \(\hat{I}_{gt}\) is generated by reconstructing the features of \(I_{gt}\) via \(E_{gt}\) and \(D_{r}^{gt}\)), sharing weights with \(\mathcal{L}_{task}\) for consistency:
\begin{equation}
\mathcal{L}_{rec} = \lambda_1 \mathcal{L}_{int}^{1} + \lambda_2 \mathcal{L}_{ssim}^{1}
\end{equation}
where \(\lambda _{1}\) and \(\lambda _{2}\) identical to those denoted as \(\lambda _{1}\) and \(\lambda _{2}\) in $\mathcal{L} _{task}$,

\(\mathcal{L}_{cosine}\) enforces semantic consistency in the latent space by minimizing the cosine distance between enhanced features \(F_{vis}^{en}\) and reference features \(F_{gt}\):
\begin{equation}
\mathcal{L}_{cosine} = \lambda _{5}\left [ 1-cosine\left ( F_{vis}^{en},F_{gt} \right )  \right ]
\label{eq:cosine}
\end{equation}
where $\lambda _{5}$ is a balance parameter that adjusts the relative importance of this latent feature alignment constraint.

\textbf{Stage 2: Image Fusion Capability Training}

The training objective of our second stage is to train \(E_{ir}\) (infrared encoder) and \(D_f\) (fusion decoder) to achieve complementary fusion of infrared and visible features. We employ the $E_{gt}$ pre-trained in Stage 1 and fix it as $E_{gt}^{froz}$ by freezing its parameters. 
For each training sample \((I_{vis}^{IVIF}, I_{ir}^{IVIF})\) sourced from the IVIF dataset,
we first perform feature extraction:

\begin{equation}
    F_{vis}=E_{gt}^{froz}\left (I_{vis}^{IVIF}\right ), F_{ir}=E_{ir}\left (I_{ir}^{IVIF}\right )
\end{equation}
where, \(F_{vis}\) is derived from the frozen \(E_{gt}^{frozen}\) and provides stable features, while \(F_{ir}\) denotes the infrared features.

Next, we conduct feature fusion and reconstruction:
\begin{equation}
    F_{fused} = \text{Concat}(F_{vis}, F_{ir}), I_f = D_f(F_{fused})
\end{equation}
where Concat represents channel-wise concatenation, and \(I_f\) is the fused image.

In Stage 2, we adopt the following loss function:
\begin{equation}
\mathcal{L}_{stage2} = \beta_1 \mathcal{L}_{int}^{2} + \beta_2 \mathcal{L}_{ssim}^{2} + \beta_3 \mathcal{L}_{grad}^{2}
\end{equation}
\(\mathcal{L} _{int}^{2}=\left \| I_{f}-max\left ( I_{ir}, I_{vis} \right )  \right \|_{1}\) ensures that the fused image \(F\) maintains pixel-level fidelity to both \(I_{ir}\)  and \(I_{vis}\) source images. \(\mathcal{L}_{ssim}^{2} = \frac{1}{2}\left\{
              \begin{aligned}
                  \left[ 1 - SSIM\left( I_{f}, I_{ir} \right) \right] + \\
                  \left[ 1 - SSIM\left( I_{f}, I_{vis} \right) \right]
              \end{aligned}
          \right\}\)
maintains structural integrity by averaging SSIM values between \(I_f\) and each source image. $\beta_{1}$, $\beta_{2}$, $\beta_{3}$  are all balance parameters that adjust the relative importance of the corresponding loss components.

\textbf{Compatibility Rationale for Inference}

In Stage 1 training, the feature distribution output by \(E_{vis}\) is aligned with that of \(E_{gt}\) through loss function constraints. This eliminates the target gap between low-light enhancement and image fusion. Mathematically, this can be expressed as a distribution similarity condition. For the feature vector space, define the feature extraction functions as follows:
\begin{equation}
     F_{vis}^{low}=E_{vis}\left (I_{vis}^{low}\right ), F_{gt}=E_{gt}\left (I_{gt}\right )
\end{equation}
where \(I_{gt}\) denotes the normal-light ground truth image during training. Stage 1 enforces the alignment using \(\mathcal{L}_{cosine}\).

After training, during inference, the feature distributions satisfy:
\begin{equation}
    dist(F_{vis}^{low},F_{gt})\to 0
\end{equation}
where $dist$ represents cosine metric. 

Thus, \(E_{vis}\) maps \(I_{vis}^{low}\) to the \(F_{normal}\) space, enabling \(D_f\) to directly process the aligned features. 

In Stage 2 training, \(D_f\) is trained on the joint distribution of \(F_{normal} \times F_{ir}\) (using features from \(E_{gt}\) and \(E_{ir}\)). During inference, \(F_{vis} \in F_{normal}\) (benefiting from stage 1), thus ensuring compatibility of the fusion process.  this design effectively eliminates feature discrepancies and facilitates efficient end-to-end fusion.

\begin{figure}[!t]
    \centering
    \includegraphics[width=\linewidth]{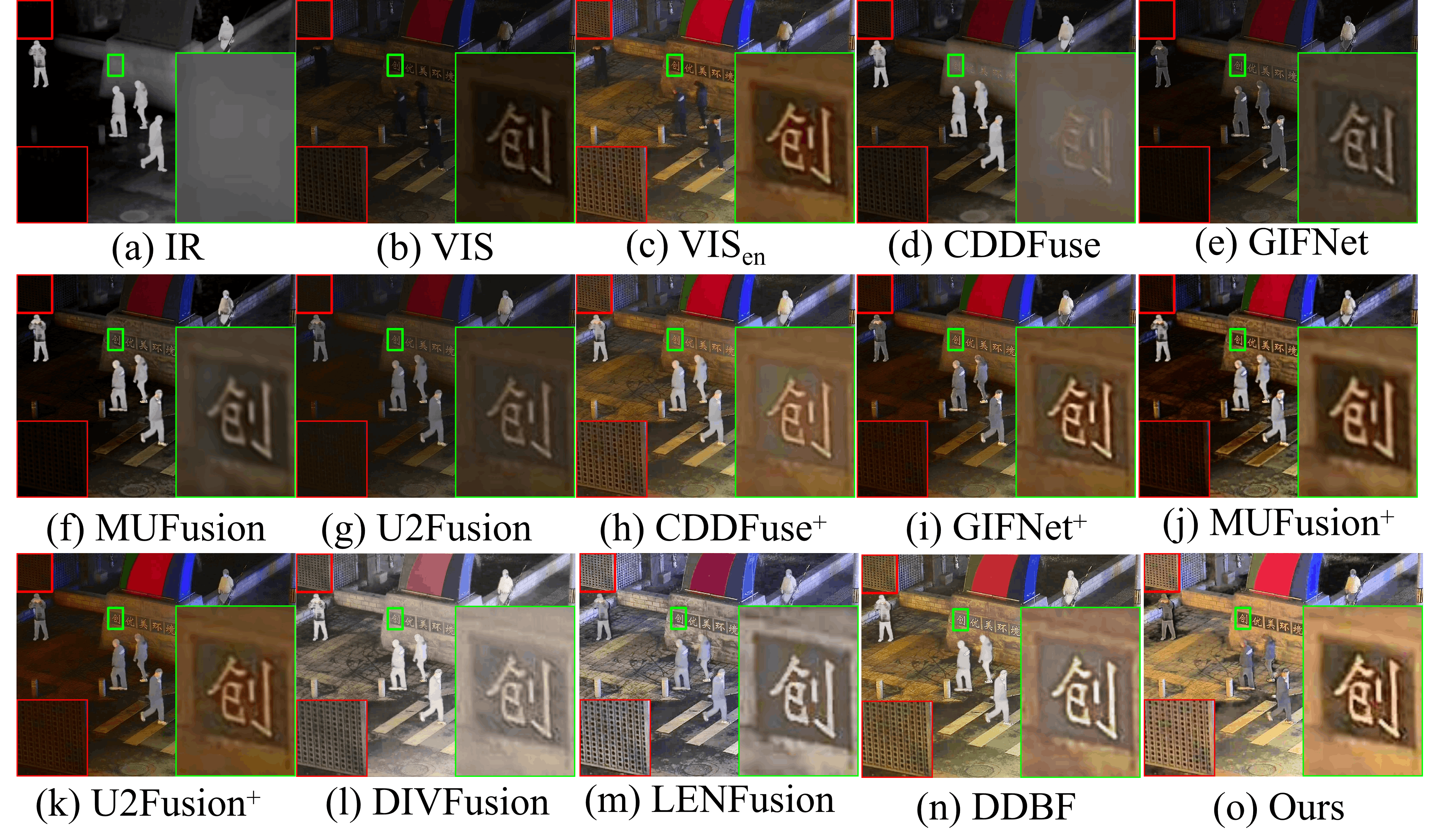} 
        \caption{Qualitative comparison of images \#010042 in LLVIP.}
    \label{fig:fusion_comparison_LLVIP}
\end{figure}

\begin{figure}[!t]
    \centering
    \includegraphics[width=\linewidth]{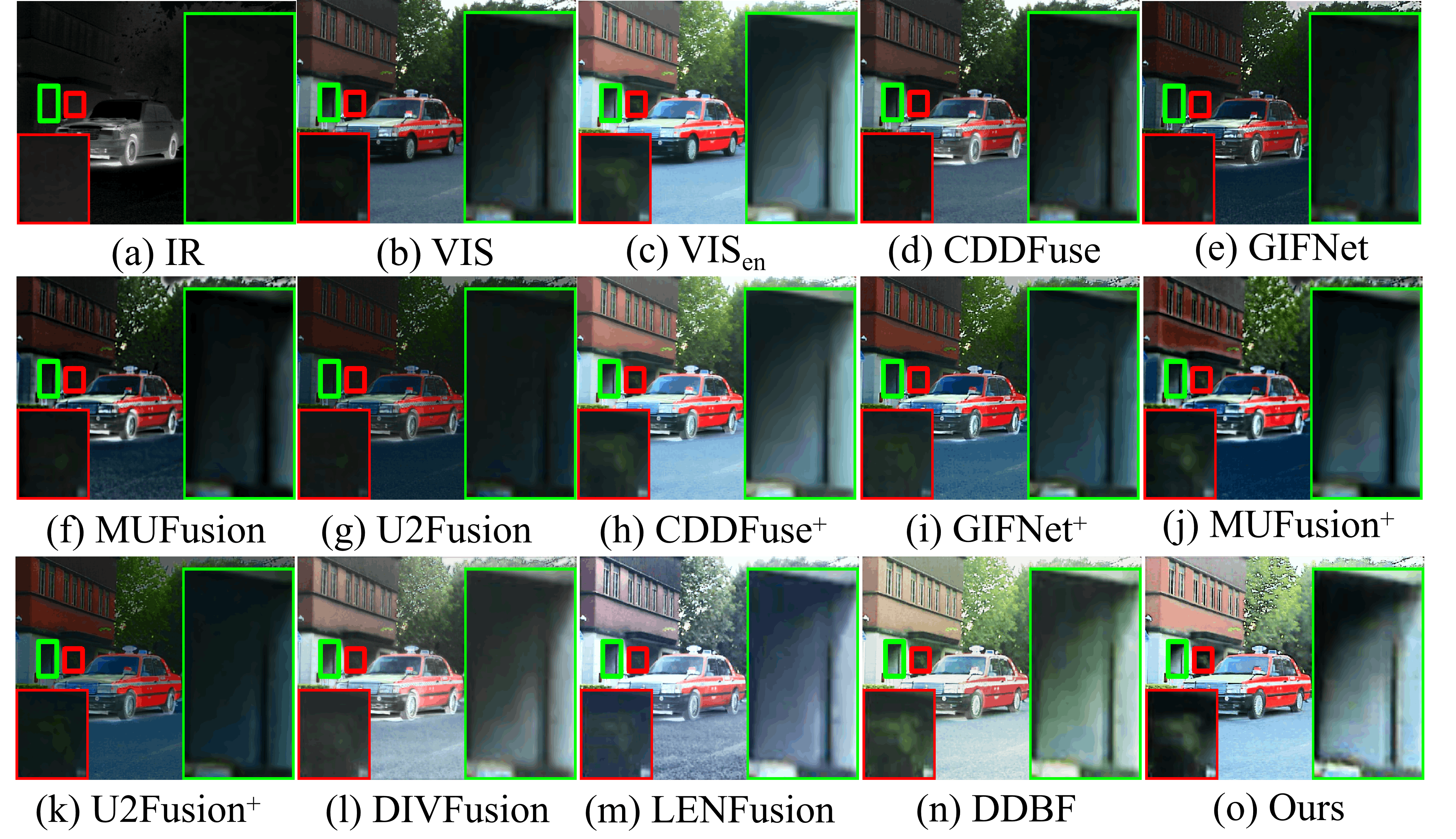} 
        \caption{Qualitative comparison of images \#00131D in MSRS.}
    \label{fig:fusion_comparison_MSRS}
\end{figure}

\begin{figure}[!t]
    \centering
    \includegraphics[width=\linewidth]{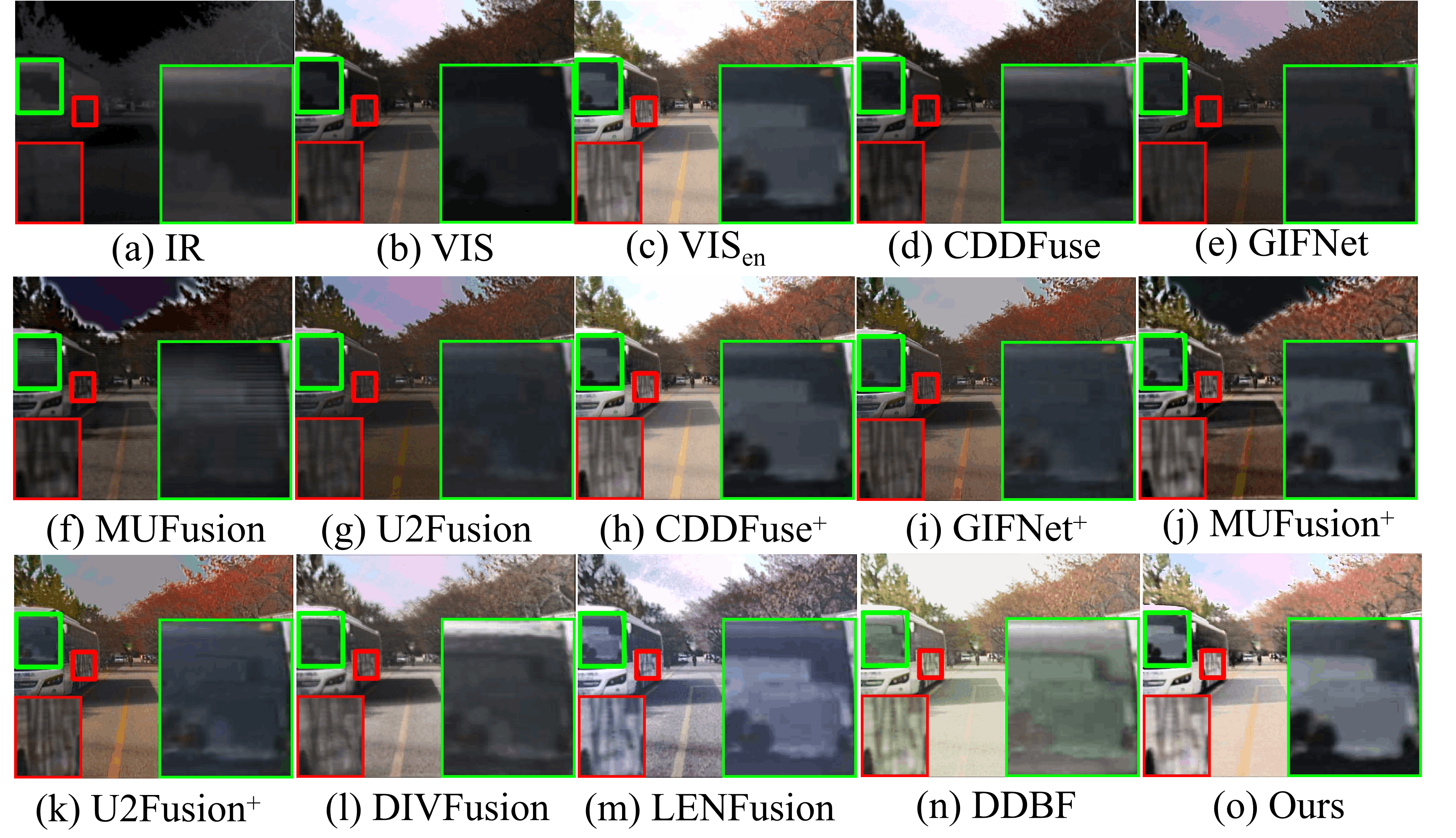} 
        \caption{Qualitative comparison of image \#I01604 in KAIST.}
    \label{fig:fusion_comparison_KAIST}
    \vspace{-0.3cm}
\end{figure}

\begin{figure}[!t]
    \centering
    \includegraphics[width=\linewidth]{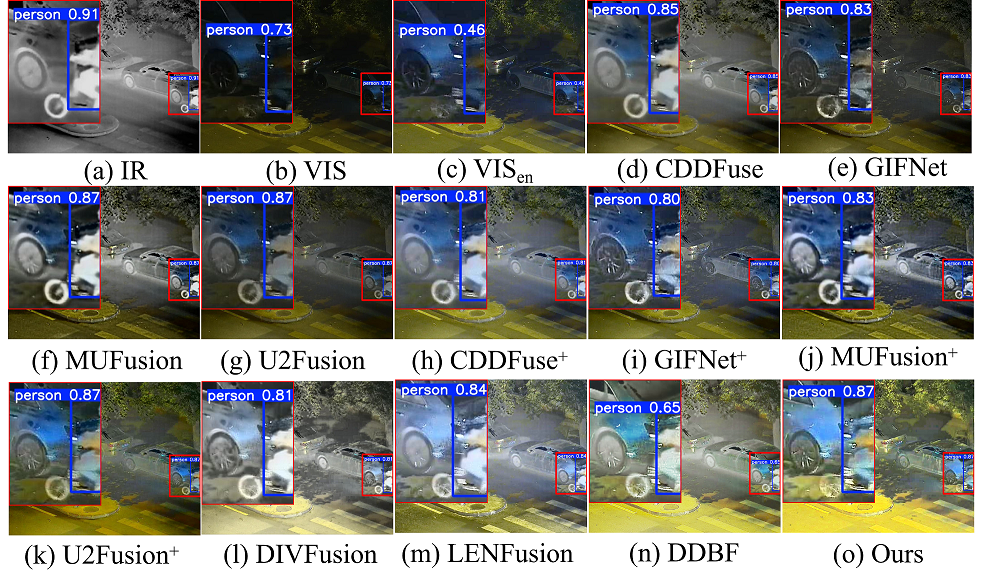} 
        \caption{Qualitative comparison of the proposed method for pedestrian detection with seven SOTA fusion methods. The source image are \#080852 from LLVIP.}
    \label{fig:fusion_comparison_detect}
\end{figure}

\begin{table*}[]
\centering
\caption{Quantitative results of five metrics on LLVIP, MSRS and KAIST datasets. \textbf{BOLD}: BEST. \underline{UNDERLINE}: SECOND BEST.}
\label{tab:quantitative_results_combined_all}
\begin{tabular}{lccccc ccccc ccccc}
\toprule
\multirow{2}{*}{Method} & \multicolumn{5}{c}{LLVIP} & \multicolumn{5}{c}{MSRS} & \multicolumn{5}{c}{KAIST} \\
\cmidrule(lr){2-6} \cmidrule(lr){7-11} \cmidrule(lr){12-16}
& EN & SF & AG & SD & CL & EN & SF & AG & SD & CL & EN & SF & AG & SD & CL \\
\midrule
CDDFuse & 7.180 & 13.283 & 3.555 & 44.708 & 0.470 & 6.878 & 12.727 & 4.090 & 46.980 & 0.147 & 6.965 & 7.568 & 2.493 & 63.920 & 0.336 \\
CDDFuse$^{+}$ & 7.348 & 13.794 & 4.369 & 48.325 & \textbf{0.567} & 7.315 & 13.071 & 4.295 & 53.076 & \underline{0.344} & \underline{7.357} & 9.470 & 3.202 & \textbf{69.156} & 0.460 \\
GIFNet & 6.734 & 17.713 & 4.588 & 37.714 & 0.409 & 6.119 & 14.628 & 3.936 & 36.874 & 0.163 & 6.458 & 7.871 & 2.190 & 40.711 & 0.344 \\
GIFNet$^{+}$ & 7.231 & 17.622 & 5.029 & 47.893 & 0.490 & 6.822 & 15.741 & 4.653 & 42.600 & 0.285 & 6.985 & 10.174 & 2.981 & 49.066 & 0.460 \\
MUFusion & 7.035 & 10.985 & 3.744 & 43.540 & 0.483 & 6.314 & 10.955 & 4.009 & 35.192 & 0.156 & 6.483 & 7.330 & 2.798 & 32.782 & 0.368 \\
MUFusion$^{+}$ & 7.302 & 12.555 & 4.802 & 48.544 & 0.520 & 6.740 & 12.013 & 4.746 & 38.947 & \textbf{0.478} & 6.922 & 9.236 & 3.837 & 38.593 & \underline{0.552} \\
U2Fusion & 6.316 & 9.621 & 2.883 & 29.066 & 0.506 & 5.478 & 8.931 & 2.841 & 24.937 & 0.239 & 6.252 & 6.261 & 2.110 & 35.465 & 0.362 \\
U2Fusion$^{+}$ & 6.725 & 9.075 & 3.074 & 32.256 & \underline{0.558} & 6.167 & 8.932 & 3.077 & 26.864 & 0.423 & 6.698 & 7.978 & 2.832 & 42.523 & \textbf{0.602} \\
DIVFusion & \textbf{7.585} & 13.716 & 4.509 & \underline{53.332} & 0.369 & \textbf{7.538} & 13.230 & 4.944 & 53.365 & 0.181 & \textbf{7.371} & 8.944 & 3.249 & 55.295 & 0.127 \\
LENFusion & 7.406 & \underline{21.504} & \underline{6.933} & 47.214 & 0.529 & \underline{7.472} & \underline{18.024} & \underline{6.858} & \underline{54.586} & 0.113 & 7.355 & 10.915 & \textbf{4.610} & 57.732 & 0.269 \\
DDBF & 7.426 & 20.925 & 6.501 & 50.014 & 0.324 & 7.071 & 15.503 & 5.137 & 50.480 & 0.178 & 6.831 & \textbf{11.864} & 3.490 & 49.148 & 0.209 \\
Ours & \underline{7.554} & \textbf{27.242} & \textbf{8.018} & \textbf{54.521} & 0.480 & 7.353 & \textbf{23.259} & \textbf{7.288} & \textbf{56.039} & 0.140 & 7.189 & \underline{11.829} & \underline{3.886} & \underline{66.005} & 0.403 \\
\bottomrule
\end{tabular}%
\end{table*}

\begin{table}[!t]
  \centering
  \caption{\centering Quantitative comparison of the proposed method for pedestrian detection with the sota fusion methods. \textbf{BOLD}: BEST. \underline{UNDERLINE}: SECOND BEST.}
  \label{tab:detect} % 标签，方便文中引用
  \resizebox{0.8\linewidth}{!}{% 自动缩放表格宽度以适应页面
    \begin{tabular}{@{}lccc@{}} % @{} 去除列两端的额外间距；l 左对齐，c 居中对齐
      \toprule
      & P & R & mAP@[0.5:0.95] \\
      \midrule
      IR  & $0.922$ & $0.900$ & $\underline{0.603}$ \\
      VIS  & $0.932$ & $0.807$ & $0.442$ \\
      VIS$_{\mathrm{en}}$  & $0.917$ & $0.79$ & $0.441$ \\
      CDDFuse  & $0.928$ & $0.886$ & $0.570$ \\
      CDDFuse$^{+}$  & $0.945$ & $0.857$ & $0.558$ \\
      GIFNet  & $0.905$ & $0.884$ & $0.537$ \\
      GIFNet$^{+}$  & $0.929$ & $0.838$ & $0.549$ \\
      MUFusion  & $0.939$ & $0.886$ & $0.548$ \\
      MUFusion$^{+}$  & $0.931$ & $0.869$ & $0.544$ \\
      U2Fusion  & $0.907$ & $\underline{0.914}$ & $0.554$ \\
      U2Fusion$^{+}$  & $0.908$ & $0.879$ & $0.541$ \\
      DIVFusion  & $0.918$ & $0.884$ & $0.556$ \\
      LENFusion  & $\underline{0.952}$ & $0.853$ & $0.517$ \\
      DDBF  & $0.933$ & $0.879$ & $0.507$ \\
      Ours  & $\textbf{0.981}$ & $\textbf{0.957}$ & $\textbf{0.677}$ \\
      \bottomrule
    \end{tabular}
    }
    \vspace{-0.6 cm}
\end{table}

\section{EXPERIMENTS}

\subsection{Experimental Setup}
\textbf{Datasets:}
% \subsubsection{Datasets:}
To fully validate the superiority of our method, we perform qualitative and quantitative comparative experiments on the LLVIP \cite{jia2021llvip}, MSRS \cite{tang2022piafusion}, and KAIST \cite{hwang2015multispectral} datasets, respectively. More experimental results are provided in the supplemental material.

\textbf{Evaluation metrics:}
Given the inherent characteristic differences between low-light enhancement and infrared visible image fusion tasks, we adopt five no-reference metrics to quantitatively evaluate the performance of each method: Entropy (EN) \cite{roberts2008assessment}; Spatial Frequency (SF) \cite{eskicioglu2002image}; Average Gradient (AG) \cite{cui2015detail}; Standard Deviation (SD) \cite{rao1997fibre}; CLIP-IQA (CL) \cite{wang2023exploring}.

\textbf{Comparison methods:}
We compare our proposed method with seven SOTA approaches: one decomposition-based method CDDFuse\cite{zhao2023cddfuse}, three unified fusion frameworks MUFusion\cite{cheng2023mufusion}, U2Fusion\cite{xu2020u2fusion}, GIFNet\cite{cheng2025one} and three nighttime infrared visible fusion methods DIVFusion\cite{tang2023divfusion}, LENFusion\cite{chen2024lenfusion}, DDBF\cite{zhang2024dispel}. For experimental fairness—given nighttime methods inherently include visible enhancement capabilities—non-nighttime methods (CDDFuse, GIFNet, MUFusion, U2Fusion) undergo an additional preprocessing step: visible images are enhanced via the SOTA low-light method LEDNet\cite{zhou2022lednet} prior to fusion, yielding the optimized variants CDDFuse\(^{+}\), GIFNet\(^{+}\), MUFusion\(^{+}\) and U2Fusion\(^{+}\).

\textbf{Implementation details:}
The proposed method employs a two-stage training strategy. In stage 1, the visible encoder is trained on real low-light images from the LOL dataset\cite{wei2018deep}, aiming to learn the enhancement and extraction of low-light features. In stage 2, the infrared encoder and fusion decoder are trained using 1,180 image pairs from the LLVIP dataset to enhance the model's capabilities in feature extraction and fusion. All experiments were conducted on an NVIDIA GeForce RTX 5080 GPU platform.
% The proposed framework is trained using a two stage strategy. In stage 1, a visible encoder is trained to learn the capabilities of low-light feature enhancement and feature extraction, utilizing real low-light images from the LOL dataset\cite{wei2018deep}. The stage 2 involves training an infrared encoder and a fusion decoder on 1,180 image pairs from the LLVIP dataset to develop their capabilities in feature extraction, fusion, and image reconstruction. All experimental procedures are implemented on an NVIDIA GeForce RTX 5080 GPU platform.

% The proposed framework employs a two-stage training strategy. Stage 1 involves training a visible encoder on real low-light images from the LOL dataset\cite{wei2018deep} to learn low-light feature enhancement and extraction. Stage 2 then trains an infrared encoder and a fusion decoder on 1,180 image pairs from the LLVIP dataset to develop their capabilities in feature extraction, fusion, and image reconstruction. All experimental procedures were implemented on an NVIDIA GeForce RTX 5080 GPU platform.

\subsection{Comparison with SOTA methods}
\textbf{Qualitative Result:} The comparative results are illustrated in Fig. \ref{fig:fusion_comparison_LLVIP}, Fig. \ref{fig:fusion_comparison_MSRS} and Fig. \ref{fig:fusion_comparison_KAIST}. Compared with other methods, our approach not only achieves adaptive luminance enhancement in low-light regions but also effectively preserves and reconstructs intricate texture details, as highlighted by the green boxes in  Fig. \ref{fig:fusion_comparison_LLVIP} (o), Fig. \ref{fig:fusion_comparison_MSRS} (o) and Fig.\ref{fig:fusion_comparison_KAIST} (o). These results fully demonstrate the superior performance and robust generalization capabilities of the proposed method.

\textbf{Quantitative Result:}
The quantitative comparison results represented in the Table \ref{tab:quantitative_results_combined_all}.
Our method ranks first in the SF, AG and SD metrics on both the LLVIP and MSRS datasets; it also achieves excellent results second only to the optimal method in the above metrics on the KAIST dataset. The stable performance across datasets not only demonstrates the strong competitiveness of the proposed method, but also directly highlights its significant superiority in the task of infrared visible image fusion.

\begin{table}[!t]
  \centering
  \small
  \caption{Quantitative results of the proposed method with its ablation version from LLVIP. \textbf{BOLD}: BEST. \underline{UNDERLINE}: SECOND BEST.}
  \label{tab:quantitative_results_ablation}
  \resizebox{0.95\linewidth}{!}{% % 修改这里：缩放至90%的文本宽度
    \begin{tabular}{@{}lcccccc@{}}
      \toprule
      & EN & SF & AG & SD & CL \\
      \midrule
      w/o DTS2 & $6.240$ & $9.208$  & $3.078$  & $23.799$  & $0.291$ \\
      w/o MSTRM  & $7.294$ & $\underline{20.844}$ & $6.164$ & $44.203$  & $\underline{0.467}$ \\
      w/o DAFEM  & $\underline{7.359}$ & $20.673$ & $\underline{6.242}$ & $\underline{47.413}$  & $0.454$ \\
      Ours  & $\textbf{7.554}$ & $\textbf{27.242}$ & $\textbf{8.018}$ & $\textbf{54.521}$  & $\textbf{0.480}$ \\
      \bottomrule
    \end{tabular}
  }
  \vspace{-0.3 cm}
\end{table}

\subsection{Ablation Study}
As shown in Table \ref{tab:quantitative_results_ablation}, our full model achieves optimal performance across all five evaluation metrics, demonstrating its comprehensive advantages in generating information-rich, detail-clear, and high-perceptual-quality fused images. Removing DTS2 causes significant drops in all metrics, confirming its fundamental role in bridging target gaps and ensuring model effectiveness. Abolishing MSTRM reduces SF, AG, and CL metrics, highlighting its critical function in enhancing texture details and visual clarity. Omitting DAFEM leads to remarkable declines in SF, AG, SD, and CL metrics, verifying its positive effect on boosting contrast and overall visual quality. In summary, the three modules (DTS2, MSTRM, DAFEM) each make unique, irreplaceable contributions to fusion quality, and their synergy is the key to our method’s excellent performance.

\subsection{Pedestrian Detection}
To verify the superiority of our method in downstream tasks, we fused 50 image pairs from the LLVIP dataset. YOLOv5 served as the reference for pedestrian detection, with parameters kept at their default settings.

\textbf{Qualitative Result:} As illustrated in Fig. \ref{fig:fusion_comparison_detect}, Compared with other methods, our approach preserves the structural details of pedestrians more comprehensively. Meanwhile, it demonstrates highly competitive accuracy in pedestrian detection tasks, which strongly validates its superior performance in feature preservation and object detection.

\textbf{Quantitative Result:}
As shown in Table \ref{tab:detect}, the quantitative results of the pedestrian detection task demonstrate that our method achieves state-of-the-art performance across all metrics. Most notably, it attains a precision of 0.981 and a recall of 0.957, significantly outperforming all other fusion methods. This indicates that the detector based on our fusion results can not only identify a higher proportion of real pedestrians (high recall) but also maintain an extremely low false positive rate (high precision).

\section{CONCLUSION}

This paper presents an innovative nighttime image fusion approach designed to circumvent the technical bottlenecks caused by the scarcity of paired training data. First, by proposing a Decoupled Two-Stage Semantic Alignment Mechanism (DTS2), we strategically segregate the low-light enhancement from the cross-modal fusion process. This paradigm enables the joint optimization of enhancement and fusion capabilities. Furthermore, to address texture degradation in nighttime scenarios, we introduce the Multi-Scale Texture Refinement Module (MSTRM) and the Darkness-Aware Feature Enhancement Module (DAFEM). These modules operate synergistically to significantly enhance detail fidelity and visual contrast in the fused results. Extensive comparative experiments across multiple benchmark datasets validate the state-of-the-art performance of our method.

\bibliographystyle{IEEEbib}
\bibliography{icme2026references}
\end{document}